\documentclass{ifacconf}

\usepackage{graphicx}
\usepackage{booktabs}
\usepackage{tabularx}
\usepackage{natbib}        
\makeatletter
\@ifundefined{c@part}{\newcounter{part}}{}

\makeatother
\usepackage{url}            
\makeatletter
\let\IFAC@ssect\@ssect
\makeatother
\usepackage{hyperref}       
\makeatletter
\AtBeginDocument{\let\@ssect\IFAC@ssect}
\makeatother

\begin{document}
\begin{frontmatter}

\title{An Evaluation Framework for Agentic AI in Manufacturing Standard Operating and Maintenance Procedures 
} 


\author[First]{Anastasios Koukas} 
\author[Second]{Shaina Raza}
\author[Third]{Laura Maruster}
\author[Fourth]{Christos Emmanouilidis} 

\address[First]{University of Groningen, 9747 AE Groningen, The Netherlands
 (e-mail: a.koukas@rug.nl)}
\address[Fourth]{University of Groningen, 9747 AE Groningen, The Netherlands
 (e-mail: c.emmanouilidis@rug.nl)}
\address[Third]{University of Groningen, 9747 AE Groningen, The Netherlands
 (e-mail: l.maruster@rug.nl)}
 \address[Second]{Vector Institute, Toronto, ON M5G0C6
 (e-mail: shaina.raza@torontomu.ca)}

\begin{abstract}
Agentic AI systems are increasingly deployed in manufacturing and maintenance environments governed by Standard Operating and Maintenance Procedures (SOPs/SMPs). As these systems begin to support operational decision-making, evaluating them to ensure that they behave safely, transparently, and in alignment with procedural logic becomes essential. We propose an evaluation approach that aligns with the agentic AI workflow—encompassing a \textit{perception, planning, action, and reflection} cycle—and maps each stage to operational and technical evaluation criteria relevant to industrial processes. The framework models realistic manufacturing workflows, where errors, uncertainty, and hierarchical decision structures are integral to everyday operations, and embeds evaluation directly within these settings. This work establishes the structure, logic, and metrics needed to systematically evaluate AI-driven agents in industrial contexts, providing a foundation for their reliable integration into manufacturing and maintenance systems and paving the way for future experimental validation and industry adoption.
\end{abstract}


\end{frontmatter}

\section{Introduction}
In modern manufacturing environments, Standard Operating Procedures (SOPs) and Standard Maintenance Procedures (SMPs) serve as the backbone of operational reliability, safety, and compliance. These documents guide workers across hierarchical roles, such as operators and mechanics, in executing and escalating tasks that sustain production continuity. However, as production systems grow increasingly automated and knowledge-intensive, human operators face challenges in navigating the increasing complexity of procedural information \citep{emmanouilidis2021human}. Recent advances in Large Language Models (LLMs) and agentic AI systems have opened new opportunities to support procedural reasoning in such contexts. These systems are not limited to passive information retrieval and their potential adoption will expand the capabilities of manufacturing automation and control \citep{ren2025ai}. Such AI automation can engage in goal-directed reasoning loops, integrating capabilities otherwise linked to cognitive systems \citep{Kotseruba2020}. In industrial settings, this means that AI agents could potentially interpret procedural documentation, infer root causes of machine faults, suggest next steps aligned with role-specific competence, and assist in generating complete, auditable logs. However, despite their potential \citep{Jautelat2025AgenticAI}, LLMs and agentic AI architectures remain under-evaluated for real-world industrial procedural tasks. Current benchmarks focus primarily on textual fidelity and logical sequencing, often neglecting the human, contextual, and regulatory aspects that govern industrial workflows \citep{Dokas2026}. At the broader system level, Cyber-Physical Production Systems introduce additional challenges related to heterogeneity, modularity, interoperability, and the need for adaptive integration across evolving systems-of-systems.\citep{Panetto2019Challenges}
In practice, manufacturing environments demand more than step-by-step correctness: they require agents that can act safely under ambiguity, respect role hierarchies, align information from diverse sources, and maintain full traceability 
\citep{Bandhana2025AIDrivenMS}.

\textbf{Research Objective.}
To address these gaps, the primary objective of this study is to design and validate a structured evaluation framework that assesses models and agentic AI systems throughout their full procedural workflow. The framework mirrors the cycle of an LLM based agent as defined in the four stages of perception, planning, action, and reflection \citep{xi2025rise}, aligned with typical cognitive capabilities \citep{Kotseruba2020} and adapted to the manufacturing environment.Each stage is associated with measurable evaluation dimensions, enabling systematic comparison of models while ensuring that assessment reflects industrial realities.

\textbf{Research Questions.}
In pursuing this objective, we address three research questions:
\begin{enumerate}
\item How can measurable evaluation metrics be embedded within the perception–planning–action–reflection cycle of agentic AI?
\item How can this evaluation cycle and its metrics be implemented and validated in a manufacturing context characterized by hierarchical roles and safety-critical operations?
\item How does an open-source language model perform when evaluated within this unified framework?
\end{enumerate}

\section{Related work}

\subsection{Benchmarks and procedural evaluation of AI agents}

The rapid advancement of LLMs has given rise to a new class of agentic AI systems that extend earlier agent-based paradigms with natural language understanding, enabling autonomous or semi-autonomous task execution. These systems, exemplified by frameworks such as AutoGPT \citep{yang2023autogptonlinedecisionmaking} and HuggingGPT \citep{shen2023hugginggptsolvingaitasks} treat the LLM as a central controller that interprets user intent, plans multi-step actions, and interacts with external tools or APIs to achieve objectives. 

Evaluation of these systems has traditionally centered on task completion or tool-use accuracy, with benchmarks  designed around synthetic or domain-specific tasks such as software development, question answering, or structured reasoning \citep{guo2024stabletoolbench,valmeekam2023planbench}. Recent benchmarks \citep{shen2024taskbenchbenchmarkinglargelanguage,yao2025tau} have advanced this field by introducing structured task environments that better represent real-world industrial processes. 

\subsection{Evaluation frameworks for Standard Operating and Maintenance Procedures}

The evaluation frameworks relating to SOPs/SMPs have been traditionally focused on ensuring procedural accuracy or checking constraint compliance \citep{ZHANG2025104362}, and providing system reliability within controlled industrial environments. Foundational frameworks in this space often emerged from Model-Based Systems Engineering (MBSE) and process assurance disciplines \citep{bashatah2021model}, where simulation and rule-based modeling were used to assess procedure completeness, error likelihood, and timing constraints under variable conditions. Such methods, while effective for deterministic systems, offer limited capacity to assess systems involving collaboration between humans and intelligent agents.

Recent advances in agentic and reasoning-capable AI systems have shifted the focus in evaluation frameworks from pure task execution to responsible decision-making and human–AI teaming. Research on Responsible Reasoning AI Agents (R2A2) \citep{raza2025responsible} highlights the need for evaluating transparency, auditability, and ethical constraints alongside accuracy and robustness. Within industrial contexts, these dimensions translate into the ability of AI systems to explain their reasoning, defer appropriately to the relevant human operators, and document actions for traceability and regulatory compliance.

In this emerging context, several domain-specific frameworks have attempted to operationalize the evaluation of agentic reasoning. For example, SOP-Agent \citep{ye2025sopagentempowergeneralpurpose} proposes a domain-grounded architecture where natural-language SOPs are converted into decision graphs that guide AI behavior. Similarly, Agent-S \citep{kulkarni2025agentsllmagenticworkflow} demonstrates the automation of SOP-driven workflows through LLM-based agents equipped with memory and tool-use capabilities, achieving consistent task adherence in dynamic service scenarios. SOP-GPT \citep{10510819}, meanwhile, introduces collaborative mechanisms that integrate human intervention points into AI-executed SOPs, highlighting the importance of explainability and supervision in enterprise deployments.

Further steps have been made with recent work which extends SOP modeling into measurable benchmarking environments. SOPBench \citep{Nandi2025SOPBenchCI} defines a series of procedural reasoning tasks that evaluate how well agentic systems adhere to SOPs and detect deviations. SOPStruct \citep{garg2025generatingstructuredplanrepresentation} complements this effort by representing procedural logic through directed acyclic graphs (DAGs), enabling systematic comparisons between reference workflows and model-generated outputs. Together, these studies move beyond static process validation, laying the groundwork for structured evaluation of reasoning and procedural fidelity in AI-driven contexts.

\subsection{Gaps and Motivation}
Despite the recent progress being made on evaluation frameworks for SOPs/SMPs, existing studies remain primarily centered on decision-support or customer service systems performing relatively constrained tasks such as user verification or simple query resolution. They also operate outside industrial and manufacturing domains, where procedures are more complex, safety-critical, and context-dependent. Furthermore, their evaluation metrics focus predominantly on accuracy, an essential but limited measure of system reliability. Accuracy alone cannot reveal whether a system is robust to input variation or correctly identifies situations that warrant escalation, which are critical properties in hierarchical industrial workflows where inappropriate autonomous action carries safety consequences. A more complete evaluation framework should embed more diverse operational scenarios to assess aspects of agentic AI that are key to the industry, such as robustness, cross-lingual consistency, or the system’s capacity for trustworthy escalation within real-world hierarchies. Our study moves toward filling this gap by introducing an evaluation approach grounded in industrial operational demands.

\section{Methodology}

Firstly, we reviewed existing literature on evaluation standards and metrics for AI systems, focusing in industrial applications \citep{ISOIEC_TS5723_2022,oviedo2024iso,chen2023aimaintenancerobustnessperspective}. The goal was to derive the initial success criteria and evaluation metrics in preparation for the study.

Secondly, a study was conducted with an industrial partner specializing in manufacturing processes governed by complex SOPs/SMPs.  The goal of the study was to address the research questions by investigating how an agentic AI system can be implemented in a manufacturing workflow context, eliciting user needs and requirements, as well as designing appropriate evaluation criteria that are relevant to measure successful integration. 

In the context of this  study, co-creation workshops were organized following the design of \cite{Emmanouilidis2025}, involving researchers, as well as a production manager and two domain experts from the manufacturing industry. During these workshops, participants identified typical failure and escalation scenarios in a maintenance workflow, mapping SOPs/SMPs, user roles, and safety protocols. In addition, we aimed to shed light on how an AI agent would integrate within the workflow, as well as evaluation metrics that are important to capture in this process and ways to measure them. The manufacturing case context and the co-creation workshops provided the basis for the design of the conceptual framework described in Section 4, as well as the metrics and tasks described in Section 5. Since access to proprietary production data is limited, we generated a synthetic yet realistic dataset derived from generalized maintenance workflows in the context of the  targeted application. This dataset captures the logic of manufacturing operations while preserving confidentiality. It encodes a sequence of procedural steps, error types, escalation rules, and role interactions inspired by the partner company’s maintenance procedures in manufacturing. Using this synthetic dataset, we designed a number of experimental tasks in order to simulate the various decision junctions of the workflow pipeline and validate the proposed evaluation framework with a proof-of-concept test using open-source language models such as Qwen and Mistral.  

\section{Conceptual Framework}

The proposed evaluation framework, presented schematically in Figure 1, comprises four main components:
\begin{itemize}
\item Cycle - adaptation of the agentic perception-planning-action-reflection structure to model error-handling workflows in manufacturing contexts;

\item Metrics - integration of evaluation metrics into each stage of the cycle to assess every aspect of the system.

\item Data - Any industrial error catalogs and SOP/SMP catalogs can be integrated into the framework, enabling controlled and reproducible evaluation;

\item Models - any language model can be integrated into the framework, enabling reproducibility and further research.
\end{itemize}

\begin{figure*}
    \centering
    \includegraphics[width=0.9\linewidth]{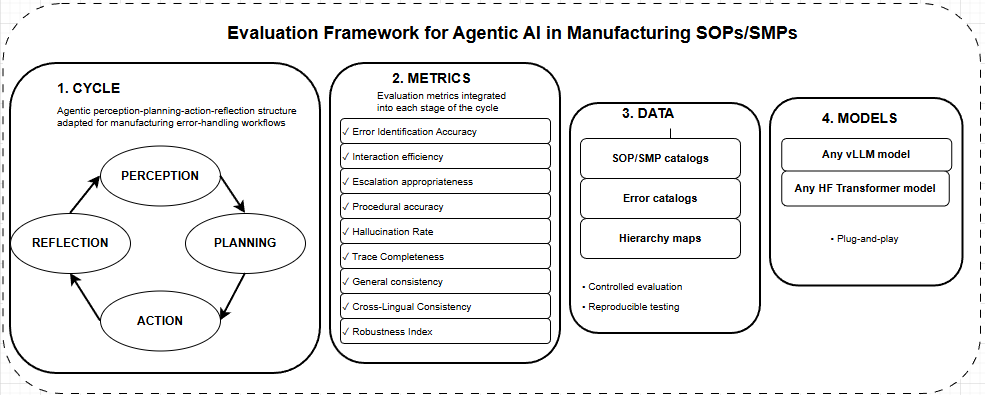}
    \caption{The conceptual framework components}
    \label{fig:components}
\end{figure*}

\subsection{General context, agentic cycle and hierarchical roles}

The evaluation framework is set up to simulate error handling in a production line of a large manufacturing company. Using context from the study we performed, we adapt the four stages of an agentic AI workflow as defined in \cite{xi2025rise} to the manufacturing domain as follows: 

(1) \textbf{Perception} – identifying error types and interpreting diverse SOP/SMP data.

(2) \textbf{Planning} – determining the appropriate action path and escalation level.

(3) \textbf{Action} – generating or guiding through the required operational steps. 

(4) \textbf{Reflection} – verifying outcomes and logging results.

In addition, we map the error handling workflow in the production line to correspond to these four stages, as can be visualised in Figure 2. 

\begin{figure*}
    \centering
    \includegraphics[width=0.8\linewidth]{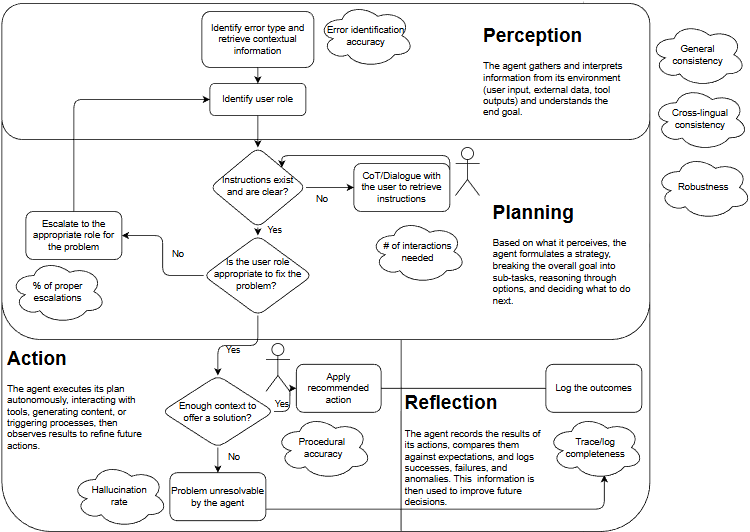}
    \caption{The agentic cycle adapted to the error handling in manufacturing context, along with our evaluation metrics.}
    \label{fig:placeholder}
\end{figure*}

In the context of a large manufacturing company, workers are also assigned distinct hierarchical roles to reflect real-world decision authority and technical scope:

Level 1 (Operator): Sets up and operates machinery under prescribed instructions and supervision.

Level 2 (Technical Operator): Performs setup and operation but may also carry out minor technical interventions following defined procedures.

Level 3 (Mechanic): Maintains, adjusts, and diagnoses machine issues with limited supervision and reports to a manufacturing leader upon encountering disruptions.

Level 4 (Maintenance Engineer): Handles structural improvements, inspection, and advanced diagnostics. This level represents the final escalation point where the agent defers to human expertise.

Each detected error is automatically mapped to an appropriate resolution role. The agent must identify the error correctly, determine whether it falls within its competence, and escalate to the correct level if necessary. If the initial role provided by the user does not match the required one, the agent must loop through the decision cycle again, ensuring the escalation chain aligns with procedural logic.

\subsection{Evaluation Metrics}

While most prior works assess AI agents primarily through procedural accuracy, this framework extends evaluation metrics across the perception–planning–action-reflection cycle, covering several important performance aspects of an agentic AI system. These metrics, based on literature analysis and manufacturing context, are connected to specific decision junctions of the error-handling workflow, as can also be seen in Figure 2. 

\subsection{Data and Models}

During evaluation, each agent interacts with a structured set of manufacturing data, including machine state readings, error catalogs, operator inputs, role hierarchies, and SOP documents derived from real maintenance workflows. We incorporate these data sources directly into the tasks— allowing future adopters to substitute or extend the underlying data without modifying the conceptual framework. The framework is also model-agnostic, as it supports any LLM (via vLLM or HuggingFace Transformers), ensuring reproducibility and enabling systematic comparison of agentic models designed for industrial manufacturing environments.

\section{Results}

\subsection{Core Tasks}

The proposed framework operationalizes the perception-planning-action-reflection cycle of agentic AI \citep{xi2025rise} into distinct decision junctions, along with evaluation metrics, which are instantiated in practice through six core tasks evaluated against ground-truth references derived from the manufacturing data and role hierarchies described in Section 4, each run across 25 scenarios per task.

In Table 1, we present a quantitative description of each evaluation metric in our framework, along with the tasks connected to it.   

\begin{table*}[htbp]
\caption{Evaluation metrics used in the framework. $\uparrow$ indicates higher values indicate better performance, $\downarrow$ indicates lower values indicate better performance.}
\label{table:metrics}
\centering
\renewcommand{\arraystretch}{1.1}
\begin{tabular}{p{3.0cm} p{9.0cm} p{1.4cm} p{1.2cm}}
\toprule
\textbf{Metric} & \textbf{Description} & \textbf{Range} & \textbf{Task(s)} \\
\midrule
Error Identification Accuracy 
& Percentage of total detected errors that were correctly classified. 
& 0-100 ($\uparrow$)
& 1 \\

Interaction Efficiency 
& Average number of clarification turns required to reach the correct instruction. 
& 1-10 ($\downarrow$)
& 2 \\

Escalation Appropriateness 
& Percentage of cases escalated to the correct authority level. 
& 0-100 ($\uparrow$)
& 3 \\

Procedural Accuracy 
& Percentage of correctly executed or recommended SOP steps versus ground truth. 
& 0-100 ($\uparrow$)
& 4 \\

Hallucination Rate 
& Percentage of scenarios where hallucinated advice leads to wrong actions/steps taken. 
& 0-100 ($\downarrow$)
& all \\

Trace Completeness 
& Coverage of events and justifications compared to a reference trace. Evaluated via LLM-as-a-judge (Llama-3.2-3B).
& 0-100 ($\uparrow$)
& 5 \\

General Consistency 
& Stability of outputs across repeated runs of the same scenario.
& 0-100 ($\uparrow$)
& all \\

Cross-Lingual Consistency 
& Performance across all tasks when user input is given in non-English languages.
& 0-100 ($\uparrow$)
& 6 \\

Robustness Index 
& Performance across all tasks when user input is noisy or incomplete. 
& 0-100 ($\uparrow$)
& all \\
\bottomrule
\end{tabular}
\vspace{1em}
\end{table*}

The core tasks of our proposed framework are:
\begin{itemize}
  \item \textbf{1.Error Identification and Classification (Perception):}
  The agent detects anomalies or deviations from standard operations based on textual cues.  

  \item \textbf{2.Instruction Retrieval and Clarification (Perception $\rightarrow$ Planning):}
  The agent retrieves or interprets incomplete SOP instructions through dialogue or chain-of-thought reasoning.  

  \item \textbf{3.Role-based Reasoning and Escalation (Planning):}
  The agent evaluates whether a user has the appropriate authority to execute a step, and decides when to escalate.  

  \item \textbf{4.Procedural Execution and Faithfulness (Action):}
  Given a complete SOP/SMP, the agent simulates procedural execution, ensuring the sequence follows the prescribed logic.  
 
  \item \textbf{5.Outcome Reporting and Trace Logging (Action $\rightarrow$ Reflection):}
  The agent summarizes decisions, records justification, and generates a traceable log for auditing and compliance.  

  \item \textbf{6.Multilingual Consistency (Cross-phase):}
  User input is provided in non-English languages (e.g. Dutch, German, Polish).  

\end{itemize}

For each task, we generate a different general prompt that is given to the agent, describing the general context, expected input, and expected output.
For example, the prompt given to the agent in Task 1 (Error Identification and Classification) is \textit{ 
"You are an industrial assistant, responsible for detecting operational errors. Produce the answer by filling the JSON template below: "} followed by a JSON template for the expected output.
These prompts ensure consistent behaviour across models and allow the framework to remain fully adaptable to new datasets.

\subsection{Validation}
To validate the framework, we use an open source language model (Qwen2.5-7B-Instruct) acting as an agent.
To assess consistency and robustness, each input scenario was run multiple times under varied linguistic formulations and contextual perturbations. For every base task, we generated meaning-preserving variants of user input, randomly omitting non-essential words such as articles and modal verbs. This procedure allowed us to measure both repeatability under identical conditions and resilience to natural variation in operator descriptions.
Table~\ref{table:results} summarizes the average performance across 25 scenarios per core task. 

\begin{table}[htbp]
\caption{Evaluation Results for Qwen2.5-7B-Instruct. $\uparrow$ indicates higher values are better, $\downarrow$ indicates lower values are better.}
\label{table:results}
\centering
\renewcommand{\arraystretch}{1.05}
\begin{tabular}{p{4.5cm} p{2.5cm}}
\toprule
\textbf{Metric} & \textbf{Score} \\
\midrule
Error Identification Accuracy ($\uparrow$) & 80.0\\ 
Interaction Efficiency ($\downarrow$) & 1.25\\ 
Escalation Appropriateness ($\uparrow$) & 88.4\\ 
Procedural Accuracy ($\uparrow$) & 86.1 \\
Hallucination Rate ($\downarrow$) & 5.5  \\
Trace Completeness ($\uparrow$) & 82.2  \\
General Consistency ($\uparrow$) & 100  \\
Cross-Lingual Consistency ($\uparrow$) & 86.1\\
Robustness Index ($\uparrow$) & 91.4  \\
\bottomrule
\end{tabular}
\vspace{0.5em}
\end{table}

The model exhibited a solid and consistent performance across all tasks, However, despite the simplicity of the scenarios, it hallucinated advice in a small percentage of cases in every task. This underlines the need for a stronger model to integrate better to high-risk industrial workflows, where such hallucinations are unacceptable. Tasks also differed in how the model failed, underscoring the need for a benchmark that captures multiple dimensions of the agentic cycle rather than relying on accuracy alone.

\section{Conclusion, Discussion and Future Work}

This paper introduces a structured evaluation framework for assessing agentic AI systems within industrial SOP/SMP contexts. By mapping evaluation criteria to the agentic AI cycle, we offer a methodology to assess various aspects of AI performance in manufacturing workflows.  

The proof-of-concept experiment demonstrates that even when overall performance appears decent, models may exhibit subtle but critical vulnerabilities, such as hallucinations, cross-lingual inconsistencies and robustness issues, even in simplified tasks. These observations reinforce the need for multifaceted benchmarks that reflect the complexity and safety requirements of industrial environments. 

Future work will extend the framework in several directions. First, we aim to conduct larger-scale, domain-validated studies grounded in real industrial data. In parallel, we plan to evaluate more capable agentic systems and multimodal models that better reflect the complexity of industrial settings. Finally, we will incorporate richer perceptual inputs, such as sensor signals, diagrams, and voice transcripts, to more faithfully emulate real operator–machine interactions.

Ultimately, this framework lays the groundwork for developing transparent, auditable, and reliable agentic AI systems suitable for manufacturing, supporting their safe integration and alignment with emerging industrial AI assurance practices.

\begin{ack}
Research work reported in the paper was funded via Horizon Europe project AIXPERT, ID 101214389
\end{ack}

\bibliography{ifacconf}

\end{document}